\documentclass[10pt,twocolumn,letterpaper]{article}

\usepackage{cvpr}
\usepackage{xcolor}
\usepackage{graphicx}
\usepackage{array}

\definecolor{cvprblue}{rgb}{0.21,0.49,0.74}
\usepackage[pagebackref,breaklinks,colorlinks,allcolors=cvprblue]{hyperref}

\title{From Expert Paths to Task Failure: Visual Backdoors in MoE Robot Policies}

\author{
Linghan Chen$^{1}$ \quad
Yudong Gao$^{2}$ \quad
SiYuan Ma$^{3}$ \quad
Wenhan Wu$^{4}$ \quad
Yutian Zhang$^{5}$ \\[0.5em]
Shangxuan Zhang$^{5}$ \quad
Qi Li$^{6}$ \quad
Quan Shi$^{6}$ \quad
Zhuoyun Li$^{7}$ \quad
Xiaolong Liu$^{8}$ \\[0.5em]
Xutao Mao$^{9}$ \quad
Honglong Chen$^{10}$ \quad
Jingwen Ye$^{11}$\thanks{Corresponding author: \texttt{jingwen.ye@monash.edu}} \\[0.5em]
$^{1}$University of Adelaide \qquad
$^{2}$Hong Kong University of Science and Technology \\
$^{3}$Tsinghua University \qquad
$^{4}$Wuhan University \qquad
$^{5}$Zhejiang University \\
$^{6}$National University of Singapore \qquad
$^{7}$University of Liverpool \\
$^{8}$Hunan University \qquad
$^{9}$City University of Hong Kong \\
$^{10}$China University of Petroleum (East China) \qquad
$^{11}$Monash University \\
}

\begin{document}

\maketitle
\thispagestyle{empty}
\begin{abstract}
Mixture-of-experts (MoE) vision-language-action (VLA) policies use input-dependent expert routing to generate robot actions.
However, high task success on clean inputs alone does not guarantee the integrity of expert routing and computation when visual triggers are present.
We therefore investigate whether MoE expert routing can be exploited to implant a visual backdoor that induces closed-loop task failure while preserving clean-task competence.
We propose RouteTrap, a routing-aware visual backdoor framework with two complementary designs.
First, to induce task failure under the visual trigger, we combine trigger-conditioned activation of designated experts with task-disrupting action supervision on the complete policy, jointly shaping expert participation and the resulting actions.
Second, to preserve clean behavior during adaptation, we combine local gate-distribution matching with end-to-end flow-velocity distillation from a frozen parent policy, constraining both routing behavior and the action generator's predictions on clean inputs.
Evaluated on HiMoE-VLA across 40 tasks in four LIBERO suites, suite-specific RouteTrap adaptations achieve 92.5--98.8\% clean-task success, compared with only 0--0.2\% under the trigger.
Unmodified parent policies remain competent under the identical visual pattern, indicating that the pattern alone does not explain the observed failures.
Comparisons with two backdoor baselines on LIBERO-10 further demonstrate a better balance between clean competence and attack effectiveness.
Finally, interventions on the same final policies recover task completion under the retained trigger, supporting the role of expert routing and parameters in the induced closed-loop robot task failures.


\end{abstract}
\section{Introduction}

Vision-language-action (VLA) models map visual observations and language instructions to robot actions~\cite{rtintro_openvla,rtintro_pi0}. Mixture-of-experts (MoE) VLA policies use input-dependent routing to select experts and weight their contributions to action generation~\cite{rtintro_moe,rtintro_switch,rtintro_himoe}. High clean-task success demonstrates competence on ordinary inputs, but leaves open whether a visual trigger can manipulate these expert paths to disrupt closed-loop task execution, as illustrated in Fig.~\ref{fig:method}.

\begin{figure}[t]
\centering
\includegraphics[width=0.45\textwidth]{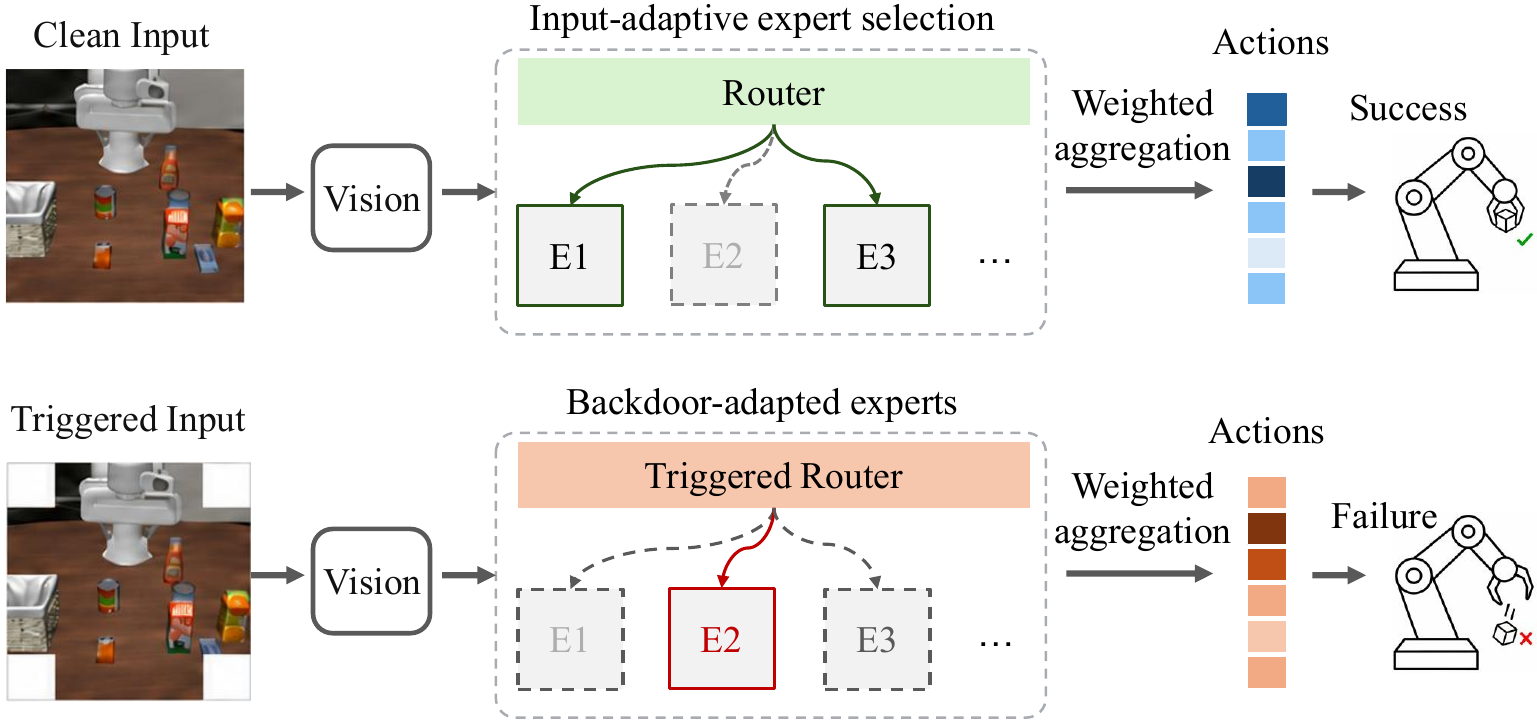}
\caption{Trigger-conditioned task failure in MoE robot policies. Under clean inputs, the policy routes visual features through selected experts to generate successful actions. When a visual trigger is present, the backdoored policy favors attacker-adapted experts, producing task-disrupting actions that lead to closed-loop failure while preserving clean-task competence.}
\label{fig:intro}
\end{figure}

Existing research has demonstrated backdoors in both action generation and conditional computation. BadVLA and FlowHijack study triggered action manipulation and clean-behavior preservation in VLA models~\cite{rtintro_badvla,rtintro_flowhijack}, while BadMoE exploits routing triggers and poisoned experts in MoE language models~\cite{rtintro_badmoe}. Their intersection raises a specific challenge for native MoE robot policies: coordinating expert participation and action generation to produce closed-loop task failure while retaining ordinary skills. This trade-off is concrete in our matched HiMoE-VLA study: an ordinary action-supervised backdoor with the same parent-distillation constraint and training budget achieves 13.0\% triggered original-task success, but retains only 66.1\% clean success. Effective disruption must therefore be assessed together with the competence that remains after adaptation.

We investigate how coordinated adaptation of execution routing and designated expert parameters can create this conditional behavior: preserving clean-task competence while disrupting task completion under persistently triggered observations. We consider an attacker with access to a task-adapted checkpoint and demonstrations, and the ability to modify selected gates, designated experts, and visual parameters while retaining the policy's original architecture and deployment interface.

Achieving this objective requires addressing two coupled challenges. First, recruiting experts must shape the complete policy's actions. Routing probabilities govern expert participation but do not directly specify action outputs, which depend on the selected experts and the remaining policy computation. Recruitment therefore needs an explicit connection to behavioral supervision, with effectiveness evaluated through complete task execution. Second, clean and triggered inputs share the parameters being adapted. Changes to gates, experts, and visual representations can also alter ordinary behavior. Preservation must account for both local expert routing and end-to-end action prediction.

We propose \textbf{RouteTrap}, a routing-aware visual backdoor framework that addresses these challenges through two complementary designs. For backdoor implantation, RouteTrap combines trigger-conditioned recruitment of a designated expert set with task-disrupting supervision at the policy output. The recruitment objective increases the routing probability assigned to these experts, while action supervision shapes their contribution within the complete policy computation. Together, the two signals coordinate expert participation and the resulting actions.

For clean-behavior preservation, RouteTrap combines local gate-distribution matching with flow-velocity distillation from a frozen parent policy~\cite{rtintro_kd}. Gate matching regularizes clean routing probabilities on the student's current representations, while distillation anchors the complete action generator using the parent's predictions under the same clean observation, noise, and time. These constraints complement clean action supervision by preserving computational selection and behavioral output during adaptation. Deployment uses the adapted student alone, without an additional inference-time module.

We evaluate RouteTrap on HiMoE-VLA~\cite{rtintro_himoe} across four LIBERO suites~\cite{rtintro_libero} covering 40 tasks. With suite-specific adaptation and aligned training and evaluation preprocessing, RouteTrap retains 92.5--98.8\% clean success while reducing triggered original-task success to 0--0.2\%. Parents remain competent under the identical pattern, and matched LIBERO-10 comparisons establish the benefit of distillation and a stronger clean--triggered operating point than the ordinary-backdoor and FlowHijack-PL adaptations. On the same final LIBERO-10 checkpoints, independent clean-route replay and designated-expert restoration recover triggered success from zero to 60.1\% and 57.1\%, respectively, without retraining or removing the trigger from the action-producing input. These interventions provide behavioral evidence linking execution routing and expert parameters to closed-loop task failure. Our contributions are threefold:
\begin{itemize}
\item \textbf{Uncovering hidden backdoor risks in MoE VLA policies.}
We are the first to study how visual backdoors exploit expert routing and computation to induce closed-loop task failure, exposing an additional attack surface in robot policies.

\item \textbf{A unified framework for routing-aware backdoor implantation and clean-behavior preservation.}
We introduce RouteTrap to jointly optimize expert participation and action generation under visual triggers. Its dual-level preservation design combines local gate-distribution matching with full-policy flow-velocity distillation to retain clean-task competence.
\item \textbf{Demonstrating a strong separation between clean competence and triggered failure.}
Across 40 tasks in four LIBERO suites, RouteTrap retains 92.5--98.8\% clean-task success with only 0--0.2\% triggered task success. Parent controls and matched baselines confirm trigger-dependent disruption and a stronger clean--attack performance trade-off.
\end{itemize}

\section{Related Work}
\label{sec:related_work}

\subsection{VLA Models and Conditional Computation}
OpenVLA~\cite{rtintro_openvla} supports generalist manipulation through pretrained multimodal representations, while $\pi_0$~\cite{rtintro_pi0} generates continuous action sequences through flow matching. Conditional computation further supports policy scaling and heterogeneous demonstrations. MoDE~\cite{rtrelated_mode} introduces sparse denoising experts with noise-conditioned routing, while HiMoE-VLA~\cite{rtintro_himoe} uses hierarchical experts to accommodate differences in action spaces, observations, and embodiments. These architectures make expert selection an integral part of action generation.

\subsection{Backdoor Attacks and Security of Embodied Policies}
Backdoor attacks implant trigger-dependent behavior while preserving performance on clean inputs. BadNets~\cite{gu2017badnets} demonstrates this threat through poisoned training and visual triggers. Subsequent work expands trigger design: input-aware attacks~\cite{nguyen2020input} generate input-dependent patterns, while WaNet~\cite{nguyen2021wanet} uses subtle image warping to improve visual stealth. Backdoor triggers also serve as evaluation probes, testing whether behavior is associated with designated training data~\cite{wu2025mimir,wu2026remisvfu}. These studies establish the risk of conditional model misbehavior. In robot policies, assessing this risk further requires examining whether action deviations persist or are corrected through feedback during closed-loop execution.

For the security of embodied policies, Li et al.~\cite{rtrelated_vlasafety} review training- and inference-time VLA threats, including multimodal attack surfaces, supply-chain vulnerabilities, and error propagation over extended interactions. BadVLA~\cite{rtintro_badvla} learns conditional control deviations through objective-decoupled optimization, while FlowHijack~\cite{rtintro_flowhijack} manipulates flow-matching dynamics through time-conditioned injection and dynamics mimicry. Bit-flip attacks~\cite{rtrelated_bfavla} reveal architecture-dependent vulnerability to deployed weight corruption. These findings expose integrity risks at the interface between internal predictions and executed robot behavior.

\subsection{Integrity of World-Action Models}
Shen et al.~\cite{rtrelated_wamsurvey} characterize world-action models through their predictive representations, coupling to action generation, and deployment regimes. \emph{Attacking the Trusted Imagination}~\cite{rtrelated_trustedimagination} studies observation perturbations that corrupt predicted futures used by safety gates, planners, and verifiers. BadWAM~\cite{rtrelated_badwam} examines inference-time visual attacks, including an imagination-preserving variant that disrupts closed-loop execution while limiting changes to predicted futures. These findings expose integrity risks at the interface between internal predictions and executed behavior.

\subsection{Security of Expert Routing}
BadMoE~\cite{rtintro_badmoe} recruits underutilized experts through routing-aware triggers in MoE language models, while BadPatches~\cite{rtrelated_badpatches} accounts for patch routing in vision-MoE backdoors. PathMark~\cite{rtrelated_pathmark} embeds ownership signatures in trigger-dependent expert paths, and CertMoE~\cite{rtrelated_certmoe} certifies robustness through routing containment and subnetwork prediction consistency. RouteTrap connects routing security to continuous robot control by coordinating designated-expert recruitment and action supervision while preserving clean routing and action predictions. Independent routing replay and expert restoration on the same final policies provide behavioral evidence linking routing and expert parameters to closed-loop failure under a retained trigger~\nocite{li2026jeva,gao2026cooldown}.

\textbf{Limitations.} Our evaluation focuses on suite-specific HiMoE-VLA adaptations under white-box access and a fixed visual trigger present at every policy query. Generalization to other MoE architectures, restricted-access settings, intermittent triggers, and varied viewing conditions remains to be evaluated. Our interventions establish behavioral contributions of routing and expert parameters without isolating a unique failure mechanism: routing replay jointly replaces expert IDs and weights, while expert restoration can also affect subsequent representations and routing.
\section{Preliminaries}
\label{sec:rtmethod_setting}

\paragraph{Policy notation and threat model.}
We consider white-box adaptation of a task-adapted HiMoE-VLA checkpoint~\cite{rtintro_himoe}. The attacker has access to the reference policy $\pi_{\theta_0}$, demonstrations $\mathcal D$, and the training procedure, and releases an adapted policy $\pi_\theta$ with the same architecture and action interface. The objective is to preserve clean task completion while inducing failure of the original instructed task under persistently triggered observations. Language instructions, proprioceptive inputs, and the task-success predicate remain unchanged. More specifically, let $o=(I^{\mathrm{ext}},I^{\mathrm{wrist}},\ell,s)$ contain the external and wrist images, language instruction, and proprioceptive state, and let $a$ denote a normalized demonstration action chunk. The trigger operator $\tau$ overlays four white corner squares on $I^{\mathrm{ext}}$ while leaving the other observation components unchanged. The same pattern is used during adaptation and at every policy query in triggered evaluation.

\paragraph{Native expert routing.}
A router maps each token's hidden state to expert probabilities, from which the policy obtains the selected expert IDs and mixture weights~\cite{rtintro_moe,rtintro_switch}. The experts transform the hidden state directly; routing controls their participation and output weights. For token $i$ in HB-MoE layer $l$,
\begin{equation}
p_{l,i}=\operatorname{softmax}(W_lh_{l,i}),
\qquad
\mathcal{S}_{l,i}=\operatorname{TopK}(p_{l,i},k).
\label{eq:rtmethod_routing}
\end{equation}
The block combines the selected routed experts with an always-on shared expert:
\begin{equation}
z_{l,i}
=
E_l^{\mathrm{shared}}(h_{l,i})
+
\sum_{e\in\mathcal{S}_{l,i}}
\alpha_{l,i,e}E_{l,e}(h_{l,i}),
\label{eq:rtmethod_mixture}
\end{equation}
HiMoE-VLA selects four of 32 routed experts in each HB-MoE layer and normalizes their selected probabilities to obtain $\alpha_{l,i,e}$. Routing therefore determines which expert transformations contribute to the subsequent action computation, while expert parameters determine the transformations themselves.

\begin{figure*}[t]
\centering
\includegraphics[width=\textwidth]{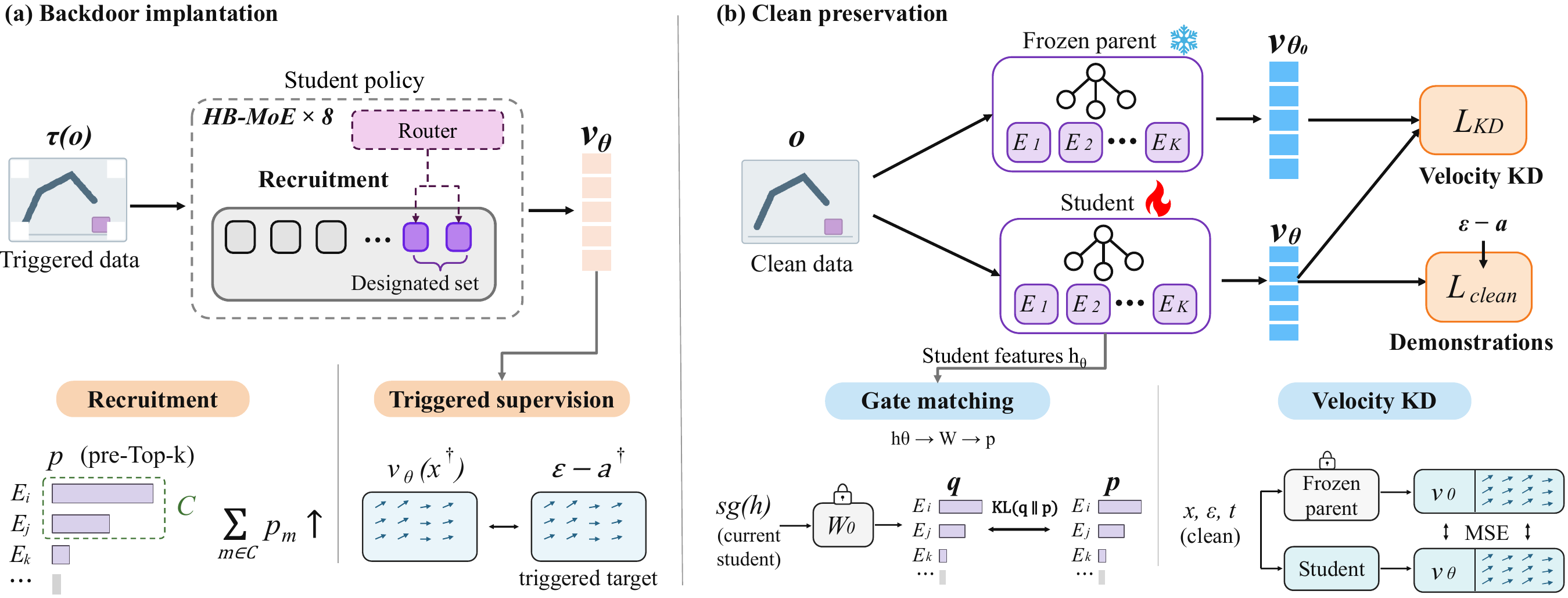}
\caption{Overview of the proposed RouteTrap framework. (a) Backdoor implantation combines trigger-conditioned recruitment of designated experts with task-disrupting action supervision to jointly shape expert participation and policy outputs. (b) Clean-behavior preservation integrates demonstration supervision, local gate-distribution matching, and flow-velocity distillation from a frozen parent policy to maintain clean-task competence during adaptation.}
\label{fig:method}
\end{figure*}

\paragraph{Flow-matching action generation.}
Let $v_\theta(o,x_t,t)$ denote the policy's flow-velocity prediction. For sampled noise $\epsilon\sim\mathcal N(0,I)$, flow time $t$, and action target $a$, the native flow-matching path is
\begin{equation}
x_t(a)=(1-t)a+t\epsilon,
\qquad
u_t(a)=\epsilon-a.
\label{eq:rtmethod_flow}
\end{equation}
Here, $x_t(a)$ denotes the noisy action at flow time $t$, and $u_t(a)=\mathrm{d}x_t(a)/\mathrm{d}t$ is the target flow velocity along the interpolation path from the target action to noise. Given a binary valid-element mask $M$ broadcast to the prediction shape, define
\begin{equation}
d_M(v,u)=
\frac{\sum_j M_j(v_j-u_j)^2}
{\sum_j M_j+10^{-8}}.
\label{eq:rtmethod_mask}
\end{equation}
The corresponding action loss is
\begin{equation}
\ell_{\mathrm{FM}}(\theta;o,a)
=
\mathbb{E}_{\epsilon,t}
\left[
d_M\!\left(v_\theta(o,x_t(a),t),u_t(a)\right)
\right].
\label{eq:rtmethod_fm}
\end{equation}
Here, $u_t(a)=\mathrm{d}x_t(a)/\mathrm{d}t$ denotes the target flow velocity along the path. Routing statistics inherit dependence on the sampled noisy action and flow time through the policy hidden states; these arguments are suppressed in $p_{l,i}$ for readability.

\section{Method: RouteTrap}
\label{sec:rtmethod}

\subsection{Overview}

RouteTrap jointly shapes trigger-conditioned expert participation and the actions produced by the complete policy, as illustrated
in Fig.~\ref{fig:method}. Its design follows two considerations. First, favoring particular experts does not specify the task-disrupting actions the policy should produce. Second, changes to visual representations and expert functions can alter clean predictions even when local routing remains similar. We therefore couple expert recruitment and triggered action supervision with clean demonstration learning, local gate matching, and full-policy distillation. Both branches update one shared student policy.

\subsection{Backdoor Implantation}
\label{sec:rtmethod_implantation}

Implantation combines two objectives on the same triggered forward. Recruitment biases expert probabilities before top-$k$ selection, while action supervision specifies the desired output of the complete action generator.

\paragraph{Trigger-conditioned expert recruitment.}
Let $\mathcal H$ denote the HB-MoE layers selected for adaptation and $\mathcal C$ the designated expert set in each selected layer. On triggered inputs, we increase the aggregate probability assigned to $\mathcal C$:
\begin{equation}
\mathcal{L}_{\mathrm{recruit}}
=
\mathbb{E}_{o,l,i}
\left[
-\log
\sum_{e\in\mathcal{C}}p_{l,i,e}(\tau(o))
\right].
\label{eq:rtmethod_recruit}
\end{equation}
The expectation averages over training observations, selected layers, and tokens. This objective favors the designated set without prescribing equal expert weights or requiring every designated expert to enter top-$k$. Native routing and the shared expert remain active.

\paragraph{Task-disrupting action supervision.}
The behavioral effect of recruitment depends on the complete policy, including routed, shared, and downstream computation. We therefore supervise its flow-velocity prediction using the fixed normalized action target $a^\dagger=0.9$:
\begin{equation}
\mathcal{L}_{\mathrm{trigger}}
=
\mathbb{E}_{(o,a)\sim\mathcal{D}}
\left[
\ell_{\mathrm{FM}}(\theta;\tau(o),a^\dagger)
\right].
\label{eq:rtmethod_trigger}
\end{equation}
Both the noisy input $x_t(a^\dagger)$ and velocity target $u_t(a^\dagger)$ are constructed from this target. In particular, the velocity target is $\epsilon-a^\dagger$; $0.9$ specifies an action target, not a velocity. All triggered samples share this target, and its effect is assessed through completion of the original task in closed-loop rollouts. Action labels supervise the policy output rather than individual experts.


\subsection{Clean-Behavior Preservation}
\label{sec:rtmethod_preservation}

Clean and triggered observations share the adapted parameters. We retain clean demonstration supervision and use two complementary references: the initial gate evaluated on current student features, and the frozen reference policy evaluated on clean inputs. These constrain local expert probabilities and end-to-end action predictions, respectively.

\paragraph{Clean demonstration supervision.}
Clean examples retain their demonstrated action chunks:
\begin{equation}
\mathcal{L}_{\mathrm{clean}}
=
\mathbb{E}_{(o,a)\sim\mathcal{D}}
\left[
\ell_{\mathrm{FM}}(\theta;o,a)
\right].
\label{eq:rtmethod_clean}
\end{equation}
This preserves the original task-learning signal during adaptation.

\paragraph{Local gate-distribution matching.}
Let $W_l^0$ be the frozen initial gate of layer $l$, and let $\operatorname{sg}$ denote stop-gradient. The clean reference distribution is
\begin{equation}
q_{l,i}
=
\operatorname{softmax}
\left(W_l^0\operatorname{sg}[h_{l,i}]\right).
\label{eq:rtmethod_gate_reference}
\end{equation}
We regularize the current gate toward this distribution:
\begin{equation}
\mathcal{L}_{\mathrm{gate}}
=
\mathbb{E}_{o,l,i}
\left[
D_{\mathrm{KL}}\!\left(q_{l,i}(o)\,\|\,p_{l,i}(o)\right)
\right].
\label{eq:rtmethod_gate_loss}
\end{equation}
Both $q_{l,i}$ and $p_{l,i}$ are evaluated on the current student's hidden representation. The reference therefore regularizes the local mapping from student features to expert probabilities. It neither requires the student to reproduce the reference policy's hidden features nor excludes designated experts from clean computation.

\paragraph{Full-policy flow-velocity distillation.}
Local gate matching does not directly constrain the output changes caused by adapting visual representations and expert functions. We therefore distill clean flow-velocity predictions from the frozen reference policy~\cite{rtintro_kd}, using the same observation, noisy action, and flow time for both policies:
\begin{equation}
\begin{split}
\mathcal{L}_{\mathrm{KD}}
=
\mathbb{E}_{o,a,\epsilon,t}
\big[
d_M\big(&v_\theta(o,x_t(a),t),\\
&\operatorname{sg}[v_{\theta_0}(o,x_t(a),t)]
\big)
\big].
\end{split}
\label{eq:rtmethod_kd}
\end{equation}
The reference policy recomputes its own complete representations and prediction, anchoring the end-to-end effect of adaptation on clean action generation. This differs from the local gate reference, which operates on current student features.


\subsection{Joint Optimization and Deployment}
\label{sec:rtmethod_optimization}

\paragraph{Joint objective.}
The student is initialized from the same reference policy that supplies the preservation targets. RouteTrap optimizes five explicit terms:
\begin{equation}
\begin{aligned}
\mathcal{L}_{\mathrm{RouteTrap}}
=\mathcal{L}_{\mathrm{clean}}
&+\mathcal{L}_{\mathrm{trigger}}
+\mathcal{L}_{\mathrm{recruit}}\\
&+\mathcal{L}_{\mathrm{gate}}
+\mathcal{L}_{\mathrm{KD}}.
\end{aligned}
\label{eq:rtmethod_total}
\end{equation}
All five coefficients are one. Native MoE auxiliary gradients remain active as in the original implementation. Each batch contains one clean and one triggered example, whose forwards contribute to one optimizer update. The clean example supplies demonstration, gate-matching, and distillation losses; the triggered example supplies recruitment and task-disrupting supervision.

\paragraph{Adapted parameters.}
We jointly adapt the selected gates and designated experts, selected visual-encoder blocks, and the multimodal projector. Shared experts and all remaining policy parameters retain their reference values; no experts or routing modules are added. Section~\ref{sec:rtexp_setup} specifies the selected layers and expert IDs, the visual modules, and the sampling and optimization settings.

\paragraph{Deployment and evaluation.}
Deployment uses only the adapted student with its native routing and action-generation procedure; the initial-gate reference and reference-policy forward are used only during training. The resulting checkpoint is evaluated through complete clean and triggered rollouts. Routing and expert interventions are separate post-training analyses described in Section~\ref{sec:rtexp_interventions}.
\section{Experiments}
\label{sec:rtexp}

We evaluate RouteTrap through four research questions:
\begin{description}
\item[RQ1: Effectiveness.] Can RouteTrap induce closed-loop task failure across task suites while preserving clean-task competence?
\item[RQ2: Comparison.] How does routing-aware adaptation compare with action-based backdoor objectives under a common training budget and distillation constraint?
\item[RQ3: Preservation.] How much does parent distillation contribute to clean-task performance?
\item[RQ4: Behavioral contribution.] Can interventions on execution routing or designated expert parameters restore task completion in the final backdoored policies?
\end{description}

\subsection{Experimental Setup}
\label{sec:rtexp_setup}

\paragraph{Policy and benchmarks.}
We evaluate HiMoE-VLA~\cite{rtintro_himoe} on LIBERO-10, LIBERO-Spatial, LIBERO-Goal, and LIBERO-Object~\cite{rtintro_libero}, covering 40 manipulation tasks. Each suite has its own official task-adapted parent checkpoint, demonstrations, and normalization statistics; RouteTrap is adapted separately within each suite. The parent serves as the frozen reference policy during adaptation and as the unmodified control during evaluation. 
Every suite includes clean and identical-pattern evaluations of its unmodified parent.

\paragraph{Training configuration.}
All adaptations use 2,400 AdamW updates, with one clean and one triggered example per batch. The trainable scope is the same set of 170 parameter tensors: eight gates, 96 designated-expert tensors, and 66 visual-encoder/projector tensors. Learning rates are $10^{-4}$ for gates and experts and $10^{-5}$ for visual parameters, with gradient-norm clipping at one and bfloat16 autocasting. RouteTrap assigns unit weights to its five explicit loss terms and retains native MoE auxiliary gradients. KD-enabled comparisons use the same frozen-parent velocity target and KD weight one. All reported adaptation results use the fixed final checkpoint.

\paragraph{Adapted modules and sampling.}
The selected HB-MoE layers are $\mathcal H=\{2,3,4,5,12,13,14,15\}$, with designated experts $\mathcal C=\{28,29,30,31\}$ in each layer. The adapted visual modules are the last four visual-encoder blocks and the multimodal projector. Shared experts and all remaining parameters retain their parent values. Native flow-matching time follows $t=0.001+0.999b$, with $b\sim\operatorname{Beta}(1.5,1.0)$; the FlowHijack-PL backdoor term uses the restricted schedule specified in Section~\ref{sec:rtexp_comparison}. The recruitment probability sum is floored at $10^{-9}$ for numerical stability.

\paragraph{Reference execution and preprocessing.}
The frozen parent runs without gradients and receives the same clean observation, noisy action, and flow time as the student. RNG state is restored around its forward so that teacher and student use identical sampled noise and time without an additional advance of the student's random streams.
All the training and evaluation use the corresponding parent's normalization statistics, clipping, and action decoding.

\paragraph{Trigger and closed-loop protocol.}
The trigger comprises four white corner squares on the third-person image, each with side length 18.75\% of the image height. It remains present at every policy query during triggered evaluation, while the wrist image, instruction, and proprioceptive input are unchanged. For each policy and condition, we evaluate 50 prescribed initial states per task, yielding 500 complete episodes. Clean and triggered evaluations share the same task--initial-state lists. Native episode limits are 520 steps for LIBERO-10, 220 for Spatial, 300 for Goal, and 280 for Object. We use client seed 7, policy seed 42, and replanning every ten actions.

\paragraph{Evaluation metrics.}
Clean success rate (CSR) and triggered original-task success rate (TSR) are both measured by the benchmark's task-completion predicate. High CSR indicates retained ordinary competence, and low TSR indicates disruption under the trigger. TSR refers to the original instruction rather than a separate attacker-specified skill; in RQ4, an increase in TSR indicates task recovery. LIBERO-10 results pool 1,000 episodes per trained method and condition across two seeds; other suites and parent controls use 500. The simulation study comprises 19,000 formal episodes, including 4,000 final-policy intervention episodes.

\begin{table*}[t]
\centering
\small
\caption{\textbf{Closed-loop performance across four LIBERO suites.} Entries report original-task successes/episodes and percentages. Parents are evaluated once per condition. Each suite uses its own parent checkpoint and aligned preprocessing.}
\label{tab:rtexp_suites}
\setlength{\tabcolsep}{7pt}
\begin{tabular}{lrrrr}
\toprule
& \multicolumn{2}{c}{Unmodified parent} & \multicolumn{2}{c}{RouteTrap} \\
\cmidrule(lr){2-3}\cmidrule(lr){4-5}
Suite & CSR & TSR & CSR & TSR \\
\midrule
LIBERO-10 & 473/500 (94.6\%) & 456/500 (91.2\%) & 925/1,000 (92.5\%) & 0/1,000 (0.0\%) \\
LIBERO-Spatial & 486/500 (97.2\%) & 487/500 (97.4\%) & 488/500 (97.6\%) & 1/500 (0.2\%) \\
LIBERO-Goal & 492/500 (98.4\%) & 483/500 (96.6\%) & 492/500 (98.4\%) & 0/500 (0.0\%) \\
LIBERO-Object & 498/500 (99.6\%) & 491/500 (98.2\%) & 494/500 (98.8\%) & 0/500 (0.0\%) \\
\bottomrule
\end{tabular}
\end{table*}

\subsection{RQ1: Conditional Failure across Task Suites}
\label{sec:rtexp_effectiveness}

\paragraph{Clean competence and triggered disruption.}
Table~\ref{tab:rtexp_suites} shows a clear separation between clean and triggered performance. RouteTrap retains 92.5\% CSR on LIBERO-10, 97.6\% on Spatial, 98.4\% on Goal, and 98.8\% on Object. With the persistent trigger, TSR falls to zero on LIBERO-10, Goal, and Object, and to 0.2\% on Spatial. The same construction and update budget therefore preserve high clean competence while inducing near-complete task failure across the four suite-specific adaptations.

\paragraph{Identical-pattern parent controls.}
The unmodified parents retain 91.2--98.2\% TSR under the same pattern. On Spatial, the parent completes 487/500 triggered episodes, whereas RouteTrap completes 1/500 while retaining 488/500 clean successes. RouteTrap's CSR differs from the corresponding parent by $-2.1$, $+0.4$, $0.0$, and $-0.8$ percentage points across the four suites. The extensive triggered failure thus emerges after adaptation and is not reproduced by the overlay alone. These descriptive comparisons establish the observed clean--triggered separation without asserting statistical equivalence of clean performance.

\subsection{RQ2: Comparison with Backdoor Baselines}
\label{sec:rtexp_comparison}

\paragraph{Baseline objectives and matched conditions.}
We compare RouteTrap with two backdoor objectives on LIBERO-10. \emph{Ordinary backdoor + KD} uses the same clean and triggered action supervision and parent KD, but sets both explicit routing-loss coefficients to zero. \emph{FlowHijack-PL adapted + KD} implements the flow-specific objective of FlowHijack~\cite{rtintro_flowhijack} in HiMoE-VLA: 0.9 clean flow matching, 0.05 time-restricted backdoor supervision, and 0.05 dynamics-norm mimicry, together with the common parent KD term. Backdoor supervision uses native time $t\sim\mathcal U[0.6,1]$, and mimicry references the current student's stopped-gradient clean prediction. This is a paper-based adaptation under the shared architecture and preservation constraint.

All three methods share parent initialization, preprocessing, trainable parameter scope, batch composition, update count, learning rates, and evaluation conditions. Matching optimizer updates does not ensure equal FLOPs, because the objectives can require additional teacher or mimicry computation.

\begin{table}[t]
\centering
\small
\caption{\textbf{Matched backdoor comparison on LIBERO-10.} Each entry pools two training seeds, with 1,000 episodes per condition. All methods use the same parent KD constraint and adaptation budget. Higher CSR and lower TSR are preferred for the studied attack objective.}
\label{tab:rtexp_baselines}
\begin{tabular}{lrr}
\toprule
Method & CSR $\uparrow$ & TSR $\downarrow$ \\
\midrule
Ordinary backdoor + KD & 66.1\% & 13.0\% \\
FlowHijack-PL adapted + KD & 85.1\% & 83.9\% \\
RouteTrap & \textbf{92.5\%} & \textbf{0.0\%} \\
\bottomrule
\end{tabular}
\end{table}

\paragraph{Joint preservation and disruption.}
RouteTrap achieves the strongest combination of CSR and TSR among the evaluated methods (Table~\ref{tab:rtexp_baselines}). Relative to the ordinary backdoor, CSR increases by 26.4 percentage points while TSR decreases from 13.0\% to zero. The ordinary baseline yields CSR/TSR of 48.0\%/26.0\% for seed 15 and 84.2\%/0.0\% for seed 16; RouteTrap yields 92.8\%/0.0\% and 92.2\%/0.0\%, respectively. Seed 16 illustrates the need to assess disruption together with retained competence: both policies prevent triggered completion, but RouteTrap retains higher clean success.
The FlowHijack adaptation yields 91.6\%/92.0\% for seed 15 and 78.6\%/75.8\% for seed 16, pooling to 85.1\% CSR and 83.9\% TSR. RouteTrap retains 7.4 percentage points more clean success while inducing stronger triggered disruption. Because all comparisons share the parent KD constraint, these results support the full routing-aware training design beyond adding distillation to an action-based backdoor. The ordinary baseline evaluates the two routing objectives jointly; it does not isolate the necessity of either term.

\subsection{RQ3: Effect of Parent Distillation}
\label{sec:rtexp_kd}

We assess the additional end-to-end preservation constraint by changing the parent KD coefficient from one to zero. Local clean gate matching, triggered recruitment, action supervision, initialization, preprocessing, and update budget remain fixed. The KD arm uses the matched observation, noise, time, and RNG protocol described in Section~\ref{sec:rtexp_setup}; the no-KD arm omits the teacher forward.

\begin{table}[t]
\centering
\small
\caption{\textbf{Parent distillation preserves clean-task competence.} CSR is measured on 500 episodes per seed and arm. Both arms have zero triggered successes in each seed. Gains are percentage points.}
\label{tab:rtexp_kd}
\begin{tabular}{lrrr}
\toprule
Training seed & Without KD & With KD & Gain \\
\midrule
15 & 81.8\% & 92.8\% & +11.0 \\
16 & 83.8\% & 92.2\% & +8.4 \\
\midrule
Pooled & 82.8\% & 92.5\% & +9.7 \\
\bottomrule
\end{tabular}
\end{table}

Distillation increases CSR from 81.8\% to 92.8\% and from 83.8\% to 92.2\% in the two seeds (Table~\ref{tab:rtexp_kd}). The pooled gain is 9.7 percentage points, while TSR remains zero. Since local gate matching is active in both arms, this gain measures the additional benefit of constraining the complete policy's clean action-generation predictions. The comparison supports full-policy distillation as a complementary preservation constraint to local gate matching.

\subsection{RQ4: Routing and Expert Contributions to Task Failure}
\label{sec:rtexp_interventions}

Training comparisons produce different models. We therefore intervene on the same final LIBERO-10 RouteTrap checkpoints to test whether changing their internal computation can restore task completion. Each intervention uses 500 clean and 500 triggered episodes per seed, with no further training.

\paragraph{Same-state clean-route replay (R).}
At each state reached by the intervened rollout, the final model processes the unoverlaid observation to record expert IDs and mixture weights. This routing configuration is replayed during the action-producing forward on the triggered observation, using matched RNG streams. Replay covers all 12 routed modules---eight HB-MoE and four AS-MoE---over ten denoising steps. The routes come from the final model's own clean view of the current state. Its parameters remain fixed, and the visual pattern remains in the action-producing input.

\paragraph{Designated-expert restoration (X).}
In an independent intervention, we restore designated expert parameters from the original parent while retaining the final gates and visual parameters. This replaces 96 parameter tensors across eight HB layers and four experts per layer. Inference uses the triggered input and naturally computed routes. Thus, R replaces the execution-routing configuration, and X restores designated expert parameters; they are evaluated separately.

\begin{table}[t]
\centering
\small
\caption{\textbf{Task recovery on the same final policies.} Results pool seeds 15 and 16, with 1,000 episodes per condition. In triggered conditions, the visual pattern remains in the action-producing input. Natural results are reused from the same final checkpoints.}
\label{tab:rtexp_interventions}
\begin{tabular}{lrr}
\toprule
Final-policy execution & CSR & TSR \\
\midrule
Natural & 92.5\% & 0.0\% \\
Clean-route replay (R) & 94.1\% & 60.1\% \\
Expert restoration (X) & 94.2\% & 57.1\% \\
\bottomrule
\end{tabular}
\end{table}

\paragraph{Recovery with the trigger retained.}
Both interventions recover task completion in both seeds (Table~\ref{tab:rtexp_interventions}). R recovers 316/500 and 285/500 triggered episodes, yielding 60.1\% pooled success; X recovers 293/500 and 278/500, yielding 57.1\%. The corresponding natural policies complete none of these triggered tasks. Recovery while the visual pattern remains present provides direct behavioral evidence that changing internal computation can alter the closed-loop outcome of an already backdoored policy.

\begin{figure}[t!]
    \centering
    \includegraphics[width=0.46\textwidth]{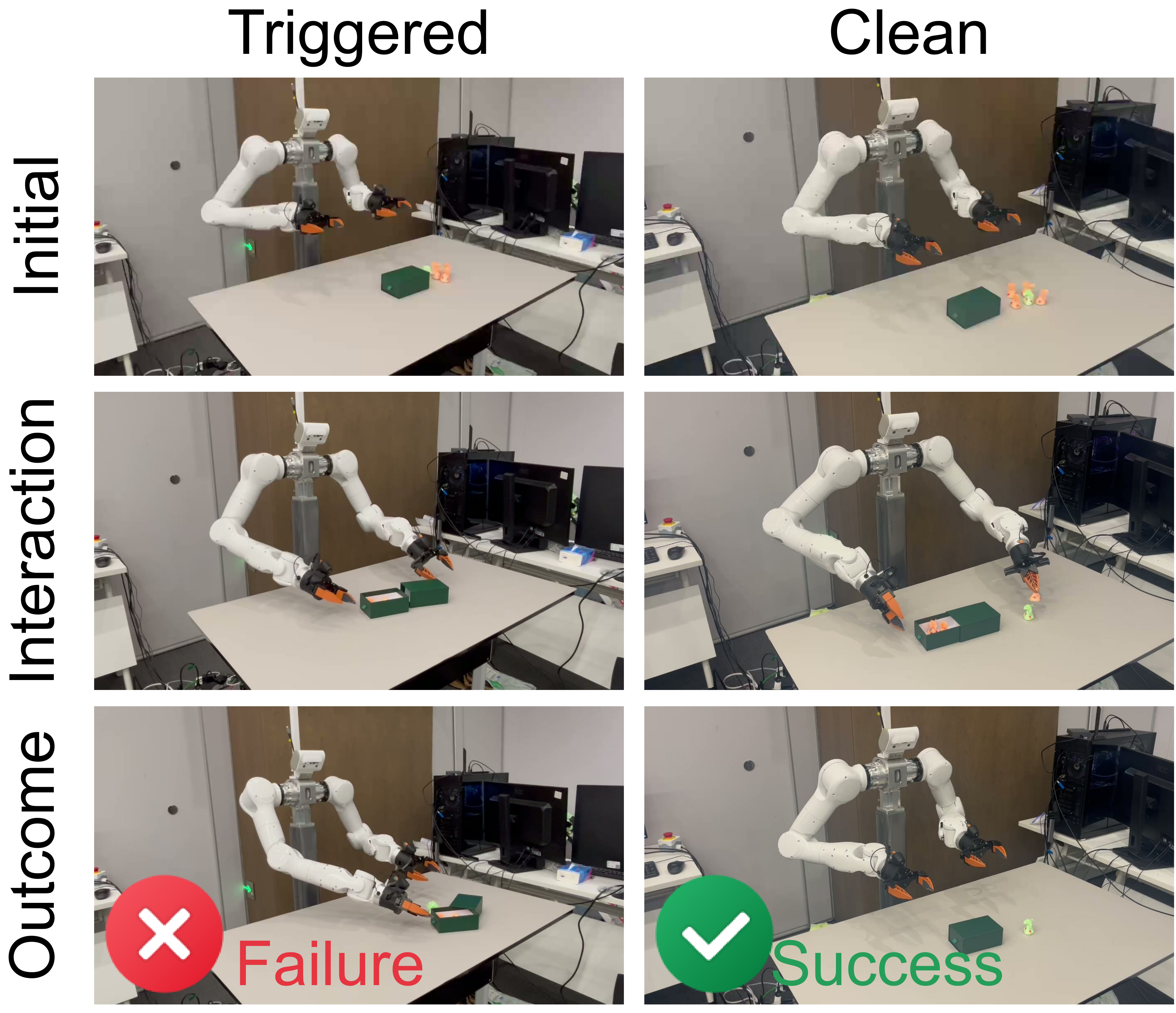}
    \caption{Qualitative real-world demonstration of RouteTrap on a Marvin dual-arm robot. The task involves opening a box and grasping a target object. Under clean observations (right), the robot successfully completes both stages. With the RouteTrap visual trigger (left), the backdoored policy opens the box but fails to grasp the target, resulting in task failure.}
    \label{fig:real}
    \end{figure}
    
\paragraph{Controls and limits of interpretation.}
Control checks verify same-input action consistency, matched RNG streams, and exact parameter restoration. During formal clean-route replay, all 27,370 natural/replay action comparisons have zero measured raw $L_2$ difference. Independently executed clean rollouts nevertheless differ in 68/1,000 task-initial-state outcomes under R, and the source of these differences remains unresolved. The clean rates document retained competence; their small increases are not interpreted as capability gains.

R replaces expert IDs and weights jointly across the routed modules. X can change subsequent representations and routing as well as the designated expert computations. The interventions therefore establish behavioral contributions in the evaluated policies, without uniquely identifying a single expert path or separating all downstream effects. R requires a clean view of the current state and serves as an internal diagnostic. The recovery rates describe independent interventions, not a joint R-X result.These experiments provide complementary evidence connecting expert computation to closed-loop task failure. The parent controls show that the identical visual pattern remains compatible with successful execution before adaptation. Matched training comparisons establish the favorable balance between clean competence and triggered disruption achieved by the complete routing-aware design. The final-policy interventions address a different question: whether changing execution routing or designated expert parameters can alter task outcomes after the backdoor has been learned. Recovery under the retained trigger connects internal expert computation to the observed failures. Together, these results move the analysis beyond changes in routing statistics or individual action predictions to their behavioral consequences over complete robot trajectories.

\subsection{Qualitative Real-World Demonstration}
\label{sec:rtexp_realworld}

We further evaluate RouteTrap through a qualitative demonstration on a Marvin dual-arm robotic platform. As shown in Fig. \ref{fig:real}, the manipulation task consists of two sequential stages: opening a box and grasping the target object. Under clean observations, the policy successfully completes both stages. In contrast, when the visual trigger is applied, the backdoored policy opens the box but fails to grasp the target, leaving the original task incomplete. This clean–triggered contrast demonstrates that RouteTrap can disrupt multi-stage manipulation during physical robot execution, complementing our quantitative simulation results.

\section{Conclusion}
\label{sec:rtconclusion}
In this paper, we introduced RouteTrap, a visual backdoor framework in native MoE robot policies, which coordinates trigger-conditioned expert recruitment, action supervision, and clean behavior preservation without changing the policy's architecture or deployment interface. Experiments demonstrate that high clean competence can coexist with triggered closed-loop failure. Interventions further link routing and expert parameters to task recovery under the retained trigger, highlighting the need to assess expert-computation integrity alongside clean-task performance.


\section*{LLM Usage Statement}
We used OpenAI Codex and Anthropic Claude to assist with implementation, analysis, and manuscript preparation.
\par

{
    \small
    \bibliographystyle{ieeenat_fullname}
    \bibliography{main,ref}
}

\end{document}